\documentclass{article}

\usepackage{microtype}
\usepackage{graphicx}
\usepackage{subcaption}
\usepackage{booktabs} 

\usepackage{xurl}
\usepackage{hyperref}

\usepackage[preprint]{icml2026}

\usepackage{amsmath}
\usepackage{amssymb}
\usepackage{mathtools}
\usepackage{amsthm}

\usepackage[capitalize,noabbrev]{cleveref}

\usepackage{xcolor}
\newcommand{\yimao}{Yimao}

\icmltitlerunning{Yimao: Goal-Centered Agents for Long-Horizon Tasks in Open Environments}

\begin{document}

\twocolumn[
  \icmltitle{Yimao: Goal-Centered Agents for Long-Horizon Tasks in Open Environments}

  \icmlsetsymbol{equal}{*}

  \begin{icmlauthorlist}
    \icmlauthor{Chengshuo Zhai}{vnet}
\icmlauthor{Haoyun Deng}{vnet}
\icmlauthor{Liye Feng}{vnet}
\icmlauthor{Josh Chen}{vnet}
\icmlauthor{Jian Liu}{vnet}
  \end{icmlauthorlist}

  \icmlaffiliation{vnet}{VNET Group, Inc., Beijing, China}
  \icmlcorrespondingauthor{Chengshuo Zhai}{zhai.chengshuo@vnet.com}

  \icmlkeywords{LLM Agents, Long-Horizon Planning, Goal Control}

  \vskip 0.3in
]

\printAffiliationsAndNotice{}

\begin{abstract}
Autonomous LLM agents working over hours or days in open environments remain prone to \emph{goal drift} and \emph{false completion}.
Inspired by how humans keep complex work anchored to active goals, we introduce \yimao{}, a goal-centered agent framework that separates persistent goal control from local execution.
\yimao{} pairs an external dynamic goal tree with a two-way Goal--Action loop: Action isolates noisy tool execution and returns structured environment feedback, while Goal keeps the root goal unchanged, fixes failed paths, and handles side tasks with clear return points to automatically resume paused tasks.
To prevent early stopping, finishing a subgoal requires verified tool receipts and a Goal-level review, while finishing the root goal runs an extra read-only check on the live environment.
Across five benchmarks---AppWorld, Terminal-Bench 2.0, BALROG, Vending-Bench, and MUD---\yimao{} consistently outperforms strong single-context and multi-agent baselines, lifting strict AppWorld scenario completion to 85.6\%, reaching 56.2\% on Terminal-Bench 2.0, and sustaining 88.9 net active hours in MUD with zero human rescues.
Controlled ablations indicate that the Goal layer drives these gains across horizons.
\end{abstract}

\section{Introduction}
\label{sec:intro}

\begin{figure*}[t]
\centering
\includegraphics[width=\textwidth]{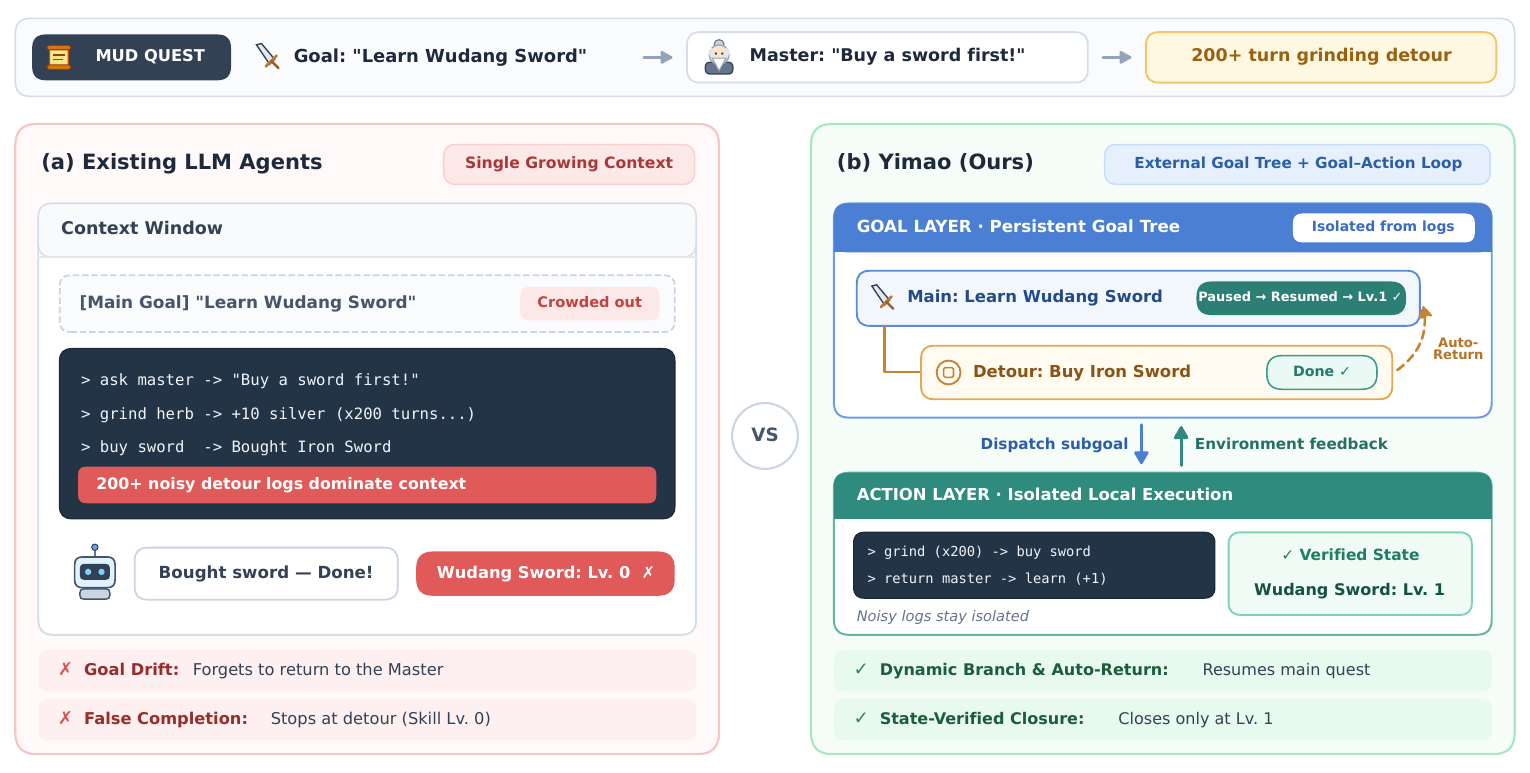}
\caption{\textbf{Preventing goal drift in long-horizon tasks.} \textbf{(a)} Existing agents mix the user goal with growing execution logs, causing \emph{goal drift} and \emph{false completion}. \textbf{(b)} \yimao{} externalizes a persistent goal tree with an isolated Goal--Action loop, enabling dynamic detouring, automatic return, and state-verified task closure.}
\label{fig:human-design}
\end{figure*}

Real-world applications increasingly require LLM agents to work independently for hours or days without human supervision.
Whether building software, managing cross-app workflows, or exploring an open environment, long-horizon tasks rarely follow a fixed plan: an agent must discover hidden requirements, take detours to resolve them, revise failed routes, and sustain progress across interruptions.
Yet even when individual steps look reasonable, existing LLM agents still struggle over long horizons, often suffering from \emph{goal drift} (forgetting the main goal after a long detour) and \emph{false completion} (stopping after a finished side step instead of achieving the real goal), as illustrated in Figure~\ref{fig:human-design}.

Recent planning agents have made strong progress in adapting to execution feedback: ReAct interleaves reasoning and actions~\citep{react2022}, AdaPlanner adjusts plans from feedback~\citep{adaplanner2023}, Plan-and-Act updates high-level plans during execution~\citep{planandact2025}, and GoalAct combines global planning with hierarchical control~\citep{goalact2025}.
However, most existing systems still store the user's goal inside a single growing execution context.
As hundreds of tool calls, error logs, and detour steps accumulate, local noise gradually crowds out what still needs to be done, leading to both contextual and inherited goal drift~\citep{arike2025goaldrift,menon2026inherited}.
Without an independent record of unfinished goals, agents also lack a reliable way to return to a paused task or verify that the final objective is truly met.

Cognitive neuroscience suggests a clear architectural principle for this challenge.
In the human brain, the prefrontal cortex maintains active goals and shields them from distraction~\citep{duncan1996goal,miller2001prefrontal}: rather than holding every low-level detail in one flat memory, people keep high-level goals separate, track where to return after a detour, and verify the real outcome before stopping~\citep{Carver1982control,Altmann2002memory}.
Inspired by this principle, we present \yimao{}, a goal-centered agent framework that separates persistent goals from local execution (Figure~\ref{fig:yimao}).
\yimao{} pairs an external goal tree with a two-way Goal--Action loop: Action runs tool steps inside an isolated local context and reports structured environment feedback, while Goal keeps the user's original objective intact and dynamically updates the tree---refining subgoals, revising failed routes, and branching detours with explicit return points.
Crucially, closing any goal is decoupled from execution and requires confirmation against real environment states rather than model self-reports.

We evaluate \yimao{} across five interactive benchmarks---AppWorld~\citep{appworld}, Terminal-Bench 2.0~\citep{terminalbench}, BALROG, Vending-Bench~\citep{vendingbench}, and live multi-day MUD---all judged strictly by real environment states or hidden unit tests (Section~\ref{sec:experiments}).
Across API workflows and terminal engineering as well as long-horizon open-world tasks, \yimao{} consistently outperforms strong single-context and multi-agent baselines, improving strict scenario completion on AppWorld by +10.1 pp over IBM CUGA (+18.0 pp over ReAct) and sustaining 88.9 net active hours in open-world MUD with zero human rescues.
Controlled ablations further show that the Goal layer drives these gains, lifting 365-day Vending-Bench bank balance by +87.2\%.

Our main contributions are threefold:
\begin{enumerate}
    \item \textbf{Dynamic persistent goal tree.} We externalize unresolved objectives into a persistent tree that adapts to environment feedback while its root goal stays immutable and links detours back to paused tasks via explicit auto-return points.
    \item \textbf{Two-way Goal--Action loop.} We isolate noisy local tool execution from global goal control, enabling bounded-overhead coordination and graded asynchronous monitoring against loops or stalls.
    \item \textbf{Independent state-verified closure.} We enforce a three-stage verification pipeline---programmatic receipt gating, Goal-level criterion review, and write-blocked read-only root checking---so no task closes on unverified claims.
\end{enumerate}

\begin{table*}[t]
\caption{\textbf{Architectural comparison with evaluated baselines.} $\checkmark$: explicit runtime enforcement; $\circ$: soft prompt-based, list-based, or partial delegation support; $\times$: absent.}
\label{tab:related-compare}
\vskip 0.1in
\centering
\small
\setlength{\tabcolsep}{6pt}
\begin{tabular}{@{}lccccc@{}}
\toprule
Method / Framework & \shortstack{External\\Goal Tree} & \shortstack{Feedback\\Adaptation} & \shortstack{Detour\\Auto-Return} & \shortstack{Isolated\\Local Loop} & \shortstack{State-Verified\\Closure} \\
\midrule
ReAct~\citep{react2022} & $\times$ & $\circ$ & $\times$ & $\times$ & $\times$ \\
Prime~\citep{primeagent2026} & $\times$ & $\circ$ & $\times$ & $\circ$ & $\times$ \\
LARA MAS~\citep{laramas2025} & $\circ$ & $\circ$ & $\times$ & $\circ$ & $\times$ \\
IBM CUGA~\citep{cuga2025} & $\circ$ & $\checkmark$ & $\times$ & $\circ$ & $\times$ \\
\midrule
\textbf{\yimao{} (Ours)} & $\checkmark$ & $\checkmark$ & $\checkmark$ & $\checkmark$ & $\checkmark$ \\
\bottomrule
\end{tabular}
\end{table*}
\section{Related Work}
\label{sec:related}

\paragraph{Long-Horizon Planning and Execution with LLM Agents.}
Many LLM agents improve multi-step behavior by coupling planning with environment feedback.
ReAct interleaves reasoning and actions~\citep{react2022}, AdaPlanner refines plans from execution feedback~\citep{adaplanner2023}, and DEPS selects subgoals from failure explanations in open worlds~\citep{deps}.
Other methods separate reasoning from execution: ReWOO decouples planning from tool observations~\citep{rewoo}, Plan-and-Act pairs a high-level Planner with a low-level Executor~\citep{planandact2025}, and GoalAct updates global plans through hierarchical skill execution~\citep{goalact2025}.
Search-based methods such as Tree of Thoughts, Graph of Thoughts, and LATS organize candidate reasoning paths~\citep{tot,got,lats}, while embodied and multi-agent systems such as SayCan, Inner Monologue, Voyager, AutoGen, and MetaGPT ground skills or coordinate agent roles~\citep{saycan,innermonologue,voyager2023,autogen,metagpt}.
More recently, open-source long-horizon harnesses such as Prime~\citep{primeagent2026} and Hermes~\citep{hermesagent2026} combine persistent execution or cross-session skills with self-improvement, while multi-agent systems such as IBM CUGA~\citep{cuga2025} and LARA MAS~\citep{laramas2025} coordinate specialized sub-agents for complex tool workflows.
However, these methods focus mainly on deciding what to try next inside a growing execution context.
In contrast, \yimao{} elevates unfinished objectives into an external persistent goal tree, using a two-way Goal--Action loop to keep long-term goals separate from noisy local execution.

\paragraph{Goal Drift, Prefrontal Control, and Goal Reasoning.}
Recent studies show that LLM agents deviate from initial objectives under competing cues~\citep{arike2025goaldrift} or inherit drift across multi-agent trajectories~\citep{menon2026inherited}, showing that longer context windows alone do not guarantee goal stability.
Cognitive neuroscience points to a similar lesson: studies of goal neglect show that understanding a goal does not keep it active during execution~\citep{duncan1996goal}, and prefrontal-cortex models emphasize active goal maintenance against distraction~\citep{miller2001prefrontal}.
Related theories of self-regulation and goal memory model how people track pending goals across interruptions and compare outcomes against target states~\citep{Carver1982control,Altmann2002memory}.
In classical AI, commitment theories~\citep{cohen1990commitment} and Goal-Driven Autonomy (GDA)~\citep{gda} likewise reason over changing objectives when unexpected events occur.
\yimao{} turns these principles into concrete runtime mechanisms for LLM agents: dynamic goal updates from feedback, explicit return points for detours, and state-verified goal closure.
\paragraph{Memory, Context Management, and Reflection.}
Another line of work tackles long horizons by managing history or reflecting on past attempts.
Context and memory systems such as MemGPT, Mem0, Generative Agents, and Agent Workflow Memory compress long histories or store past experience for later retrieval~\citep{memgpt,mem0,generativeagents,awm}.
Reflection methods such as Self-Refine and Reflexion critique previous outputs using model-generated feedback~\citep{selfrefine,reflexion2023}.
While valuable, these approaches primarily manage what happened in the past or rely on model self-critique.
\yimao{} addresses a complementary control problem: tracking what still remains unfinished, ensuring paused tasks resume after detours, and closing goals only when the real environment state confirms completion.

\paragraph{Interactive Benchmarks for Long-Horizon Agents.}
Recent benchmarks evaluate LLM agents across diverse interactive settings, including general environments (AgentBench, AgentBoard)~\citep{agentbench,agentboard}, live web and OS workflows (WebArena, OSWorld)~\citep{webarena,osworld}, software engineering (SWE-bench)~\citep{swebench}, state-checked tool use ($\tau$-bench)~\citep{taubench}, and text-based games (TextWorld, BALROG)~\citep{textworld,balrog}.
Table~\ref{tab:related-compare} summarizes how \yimao{} differs from representative long-horizon agent frameworks across five core control dimensions.

\section{Method}
\label{sec:method}

\begin{figure*}[t]
\centering
\includegraphics[width=\textwidth]{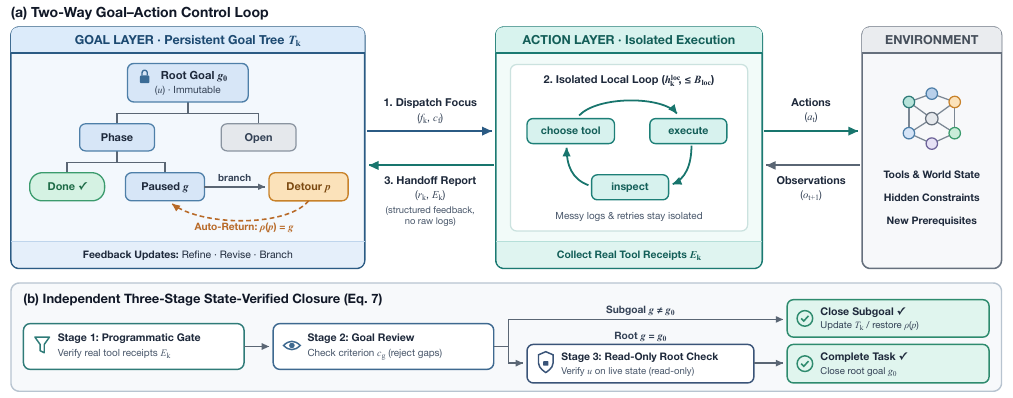}
\caption{\textbf{Overview of the \yimao{} framework.} \textbf{(a)} A two-way Goal--Action loop separates an external goal tree $T_k$ from isolated local execution: $T_k$ keeps the user's root goal $g_0$ immutable, updates subgoals from feedback (refine, revise, or branch a detour $p$), and records an auto-return link $\rho(p)=g$ to restore paused goals once $p$ succeeds, while Action isolates noisy tool logs and reports real receipts. \textbf{(b)} Closing a subgoal ($g \neq g_0$) requires real tool receipts and Goal review, whereas closing the final root goal ($g = g_0$) triggers an additional read-only check on the live environment state.}
\label{fig:yimao}
\end{figure*}


\subsection{Problem Formulation and Overview}
\label{sec:method-overview}
We consider a long-horizon task in a partially observable interactive environment $(\mathcal{S}, \mathcal{A}, \mathcal{O}, \mathcal{T})$, where an agent starts from an initial state $s_0 \in \mathcal{S}$ and must achieve a user goal $u$ without human supervision.
At step $t$, taking action $a_t \in \mathcal{A}$ transitions the environment to $s_{t+1} \sim \mathcal{T}(s_t, a_t)$ and returns observation $o_{t+1} \in \mathcal{O}$.
Success is judged strictly by an external state-verification predicate $Y(s_T, u) \in \{0,1\}$ at termination rather than by the agent's own claim.

Standard single-context agents generate actions directly from a growing trajectory history $h_t = (o_0, a_0, \dots, o_t)$:
\begin{equation}
a_t \sim \pi_{\text{LLM}}(u, h_t).
\label{eq:single-context}
\end{equation}
Over hundreds of steps, retries, error logs, and detour outputs dominate $h_t$, crowding out $u$ and causing both \emph{goal drift} and \emph{false completion}.

\yimao{} resolves this by decoupling persistent goal state from local execution (Figure~\ref{fig:yimao}).
Instead of Eq.~\eqref{eq:single-context}, \yimao{} maintains a structured control state $(T_k, f_k)$ in a high-level \textbf{Goal} layer---where $T_k$ is an external \emph{persistent goal tree} and $f_k$ is the active focus node---and runs step-by-step tool calls inside an isolated local context $h_k^{\text{loc}}$ in the \textbf{Action} layer.

\subsection{Dynamic Persistent Goal Tree and Auto-Return}
\label{sec:method-tree}
We represent the external goal tree at review round $k$ as a directed tree with explicit return links:
\begin{equation}
T_k = (V_k, A_k, \rho_k),
\label{eq:goal-tree}
\end{equation}
where each node $v = (\mathrm{desc}_v, c_v, \sigma_v) \in V_k$ stores a natural-language objective $\mathrm{desc}_v$, a concrete success criterion $c_v$, and a lifecycle state $\sigma_v \in \{\texttt{open},$ $\texttt{active},$ $\texttt{paused},$ $\texttt{done},$ $\texttt{failed}\}$.
The root node $g_0 \in V_k$ holds the user's original goal $u$ and is immutable, ensuring local replanning can never overwrite root intent.

\paragraph{Dynamic updates from environment feedback.}
Because open-world routes are rarely known upfront, Goal dynamically evolves $T_k$ whenever Action reports new environment feedback. Specifically, Goal can \emph{refine} a coarse objective into concrete child subgoals as environment details emerge, \emph{revise} a blocked or fruitless route by marking it \texttt{failed} and adding an alternative sibling path under the same parent, or \emph{branch} a detour node $p$ whenever an unexpected prerequisite blocks the active goal $g$.

\begin{figure}[t]
\centering
\includegraphics[width=\columnwidth]{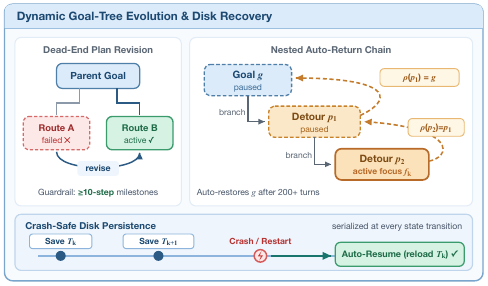}
\caption{\textbf{Dynamic goal-tree evolution and crash-safe disk recovery.} \textbf{Left:} dead-end route revision under milestone granularity guardrails ($\ge 10$ steps). \textbf{Right:} nested detour branching with explicit acyclic auto-return links $\rho(p_2) = p_1 \to g$, restoring paused goals even after 200+ detour turns. \textbf{Bottom:} serializing $T_k$ to disk at every state transition enables fast auto-resume by reloading $T_k$ after crashes.}
\label{fig:tree-evolution}
\end{figure}

\paragraph{Explicit return links (Auto-Return).}
The partial map $\rho_k: V_k \rightharpoonup V_k$ records return targets for detours.
When active goal $g$ encounters a hidden prerequisite $p$, \yimao{} pauses $g$, attaches $p$, and records an explicit return link:
\begin{equation}
\begin{aligned}
\sigma(g) &\leftarrow \texttt{paused}, & V_{k+1} &\leftarrow V_k \cup \{p\}, \\
A_{k+1} &\leftarrow A_k \cup \{(g,p)\}, & \rho_{k+1}(p) &\leftarrow g,\; f_{k+1} \leftarrow p.
\end{aligned}
\label{eq:branch}
\end{equation}
Nested detours naturally form an acyclic return chain $\rho(p_2) = p_1 \to g$ (Figure~\ref{fig:tree-evolution}).
Let $\mathcal{P}(g) = \{p \in V_k : \rho_k(p) = g\}$ denote all prerequisites linked to $g$.
Once every prerequisite $p \in \mathcal{P}(g)$ reaches $\sigma(p) = \texttt{done}$, the runtime automatically restores $g$:
\begin{equation}
\begin{aligned}
\forall p \in \mathcal{P}(g),\; \sigma(p) = \texttt{done} \implies \\
\sigma(g) \leftarrow \texttt{active},\quad f_{k+1} \leftarrow g.
\end{aligned}
\label{eq:return}
\end{equation}
Because return links live in $T_k$ rather than in the execution prompt, \yimao{} reliably resumes paused main tasks even after 200+ detour turns.
To keep scheduling practical at scale, \yimao{} also enforces a milestone granularity guardrail (avoiding micro-splits under 10 steps) and persists $T_k$ to disk at every transition for crash-safe recovery (0.39s auto-resume; Figure~\ref{fig:tree-evolution}).

\subsection{Two-Way Goal--Action Control Loop}
\label{sec:method-loop}
\begin{algorithm}[tb]
\caption{Two-Way Goal--Action Loop in \yimao{}}
\label{alg:yimao}
\begin{algorithmic}[1]
  \STATE {\bfseries Input:} User goal $u$, budgets $B_{\text{loc}}, K_{\max}$.
  \STATE {\bfseries Init:} $T_0 \leftarrow (\{g_0(u)\}, \emptyset, \emptyset)$, $f_0 \leftarrow g_0$, $k \leftarrow 0$.
  \WHILE{$\sigma(g_0) \neq \texttt{done}$ {\bfseries and} $k < K_{\max}$}
    \STATE $(r_k, E_k) \leftarrow \mathrm{Action}(f_k, c_{f_k}, h_k^{\text{loc}}; B_{\text{loc}})$
    \IF{$\neg\,\mathrm{Gate}_{\text{prog}}(E_k)$}
      \STATE Reject report; continue $f_k$ with feedback
    \ELSE
      \STATE Goal reviews $(T_k, f_k, r_k, E_k)$ and selects $m_k$
      \IF{$m_k = \texttt{branch}(p)$}
        \STATE Pause $f_k$, link $\rho(p) \leftarrow f_k$, set $f_{k+1} \leftarrow p$
      \ELSIF{$m_k = \texttt{accept}$}
        \IF{$f_k \neq g_0$}
          \STATE $\sigma(f_k) \leftarrow \texttt{done}$; restore $\rho(f_k)$ or pick next \texttt{open} node
        \ELSIF{$\mathrm{Verify}_{\text{RO}}(u, s_t)$}
          \STATE $\sigma(g_0) \leftarrow \texttt{done}$
      
        \ELSE
          \STATE Reopen $g_0$ with gap feedback
        \ENDIF
      \ELSE
        \STATE Update $(T_{k+1}, f_{k+1})$ with $m_k$
      \ENDIF
    \ENDIF
    \STATE $k \leftarrow k + 1$
  \ENDWHILE
  \STATE {\bfseries return} Final environment state $s_T$
\end{algorithmic}
\end{algorithm}
\yimao{} alternates Action segments and Goal review rounds (Algorithm~\ref{alg:yimao}).

\paragraph{Isolated Action segment.}
At round $k$, Goal dispatches the active focus $f_k$ and its criterion $c_{f_k}$ to Action (Figure~\ref{fig:yimao}(a)).
Inside an isolated local context $h_k^{\text{loc}}$, Action runs a local \emph{choose tool $\to$ execute $\to$ inspect} loop for up to $B_{\text{loc}}$ steps---exchanging actions $a_t$ and observations $o_{t+1}$ with the environment---until $f_k$ appears finished, a blocker occurs, or the budget $B_{\text{loc}}$ is reached:
\begin{equation}
(r_k, E_k) = \mathrm{Action}\big(f_k, c_{f_k}, h_k^{\text{loc}};\, B_{\text{loc}}\big),
\label{eq:action}
\end{equation}
where $r_k$ is a compact structured handoff report (observed state changes and blockers) and $E_k$ is the set of real tool receipts and artifact references produced during this segment.
All raw tool outputs, retries, and repetitive loops remain confined to $h_k^{\text{loc}}$ and never enter the Goal layer.

\begin{figure}[t]
\centering
\includegraphics[width=\columnwidth]{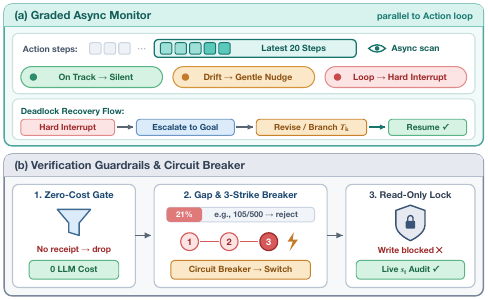}
\caption{\textbf{Runtime monitoring and verification guardrails.} \textbf{(a)} A 20-step sliding-window async monitor runs in parallel with Action and applies graded escalation (silent tracking, gentle nudge, or hard interrupt), escalating hard interrupts back to Goal review to resolve loops and resume progress. \textbf{(b)} Verification guardrails combine a zero-cost receipt gate (0 LLM cost), quantitative gap rejection with a three-strike circuit breaker, and a write-blocked read-only root audit on live state $s_t$.}
\label{fig:monitor-verify}
\end{figure}

\paragraph{Goal review and bounded overhead.}
Goal consumes only the persistent tree $T_k$ and the compact handoff $(r_k, E_k)$ to choose a transition operator $m_k \in \{\texttt{continue},$ $\texttt{refine},$ $\texttt{revise},$ $\texttt{branch},$ $\texttt{accept}\}$:
\begin{equation}
(T_{k+1}, f_{k+1}) = \mathrm{Goal}\big(T_k, f_k, r_k, E_k\big).
\label{eq:goal}
\end{equation}
Because Action handles routine multi-step work locally within budget $B_{\text{loc}}$, Goal is invoked only at meaningful milestones or blockers rather than at every tool call, keeping coordination cost low over long horizons.
In parallel, a background monitor scans the last 20 Action steps with graded escalation---silent on track, nudging on drift, and hard-interrupting stalls (Figure~\ref{fig:monitor-verify}(a)).

\subsection{Independent State-Verified Closure}
\label{sec:method-verify}
To prevent \emph{false completion}, \yimao{} strictly separates execution from acceptance (Figure~\ref{fig:yimao}(b)).
Closing any subgoal ($g \neq g_0$) requires passing Stages~1 and~2, whereas closing the final root goal ($g = g_0$) additionally triggers Stage~3:
\begin{equation}
\begin{aligned}
\mathrm{Accept}(g, r_k, E_k) =\;&
\mathrm{Gate}_{\text{prog}}(E_k) \\
&\wedge\; \mathrm{Rev}_{\text{goal}}(c_g, r_k, E_k) \\
&\wedge\; \big(g \neq g_0 \;\vee\; \mathrm{Verify}_{\text{RO}}(u, s_t)\big).
\end{aligned}
\label{eq:verify}
\end{equation}

\paragraph{Programmatic evidence gate ($\mathrm{Gate}_{\text{prog}}$).}
Deterministic runtime checks first verify that Action's report $r_k$ cites valid tool receipts or output artifacts in $E_k$ from the current segment, blocking unsupported claims before invoking Goal.

\paragraph{Goal-level independent review ($\mathrm{Rev}_{\text{goal}}$).}
Goal then evaluates the observed environment state in $(r_k, E_k)$ against the concrete criterion $c_g$ and parent phase requirements. Incomplete or partial work is rejected with explicit gap feedback for targeted fixing, and repeated rejections trigger a three-strike circuit breaker that forces a plan switch (Figure~\ref{fig:monitor-verify}(b)).

\paragraph{Read-only root verification ($\mathrm{Verify}_{\text{RO}}$).}
Before closing the root goal $g_0$, \yimao{} restricts the tool interface to read-only inspection commands (disabling mutating API, shell, or game actions) and checks every requirement in $u$ against the live state $s_t$. If any requirement is unmet, closure is rejected and the discrepancy is returned to Goal for targeted remediation, preventing premature termination and unintended side effects.

\section{Experiments}
\label{sec:experiments}

\subsection{Benchmarks, Baselines, and Setup}
\label{sec:exp-benchmarks}
We evaluate \yimao{} on five interactive benchmarks spanning multi-step engineering workflows to multi-day open-world environments; across all five, outcomes are judged strictly by external environment states or hidden unit tests rather than agent self-reports.

\textbf{MUD Environment.} A live, richly structured Wuxia text-based MUD mirroring real-world open-ended complexity. Using only text commands and game feedback (without access to server source code), an agent must uncover hidden prerequisites, take long resource-gathering detours, return to paused main quests, and advance core skills while avoiding fatal traps, tracked via exploration breadth (locations, skills, earning routes, and travel modes), unattended stability (stalls and human rescues), and cumulative peak XP.

\textbf{BALROG.} A long-horizon, sparse-reward game benchmark testing exploration and replanning across procedurally generated environments. We evaluate on its two long-horizon environments: \emph{TextWorld}, a text-based interactive fiction suite requiring multi-room navigation, prerequisite tracking, and object manipulation; and \emph{NetHack}, a partially observable roguelike dungeon crawler with sparse rewards, permanent death, and extreme horizon length requiring sustained survival and multi-level exploration.

\textbf{Vending-Bench.} A multi-month business simulation~\citep{vendingbench} where an agent operates a vending machine via 22 tools (sourcing, pricing, restocking, customer support, and cash flow), with final bank balance (\texteuro{}) as the primary metric alongside cumulative revenue, gross margin, terminal dead inventory, and average selling price.

\textbf{AppWorld.} A stateful multi-app coding benchmark~\citep{appworld} covering 9 everyday apps (email, messaging, banking, shopping, files, etc.) exposed via APIs. On the full test\_challenge split (417 tasks across 139 scenarios), official metrics are Task Goal Completion (TGC) and the stricter Scenario Goal Completion (SGC).

\textbf{Terminal-Bench 2.0.} A real-world containerized Linux terminal benchmark~\citep{terminalbench} of 89 tasks spanning coding, debugging, environment setup, and system administration, evaluated by hidden unit-test Pass Rate.

\textbf{Baselines and controlled setup.} To isolate architectural gains from model capacity, all controlled comparisons use matched backbone LLMs, identical tool interfaces, and zero weight fine-tuning. On each benchmark, we compare against its official baselines and representative frameworks---spanning single-context agents (ReAct, Official Single-Agent), open-source long-horizon harnesses (Prime), and multi-agent systems (IBM CUGA, LARA MAS).

\begin{figure*}[t]
\centering
\includegraphics[width=\textwidth]{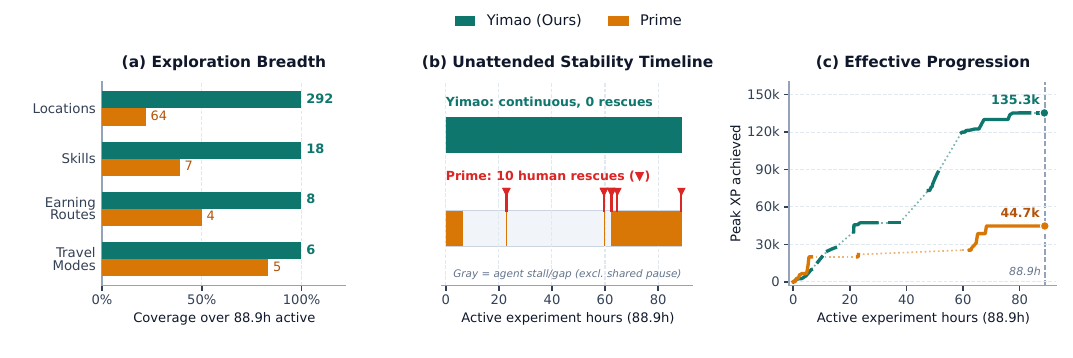}
\caption{\textbf{Multi-day open-world capability in the live MUD game over 88.9 net active hours.}
\textbf{(a) Exploration breadth:} the y-axis lists four exploration dimensions (locations, skills, earning routes, and travel modes), and the x-axis shows relative coverage normalized to the higher agent with exact counts labeled beside each bar.
\textbf{(b) Unattended stability timeline:} the x-axis shows active experiment hours (0--88.9h) for \yimao{} and Prime; colored bands mark active execution, gray segments mark agent-side stalls, and red triangles ($\blacktriangledown$) mark the 10 post-start human rescues needed by Prime (zero for \yimao{}).
\textbf{(c) Effective progression:} the x-axis shows active experiment hours and the y-axis shows cumulative peak XP achieved, where \yimao{} reaches a 3.03$\times$ peak lead; dotted segments mark unobserved gaps over 2h without interpolation.}
\label{fig:mud-multiday}
\end{figure*}

\subsection{Open-World Long-Horizon Capability Evaluation}
\label{sc:exp-mud}
To evaluate open-ended exploration, unattended stability, and delayed-reward progression without fixed scripts, we compare \yimao{} against Prime (a single-context agent with a persistent Python shell) in a live text-based MUD game.
We analyze our longest matched multi-day run under the same model, temperature~$0.8$, and start time, covering 88.9~net active hours after removing shared external pauses and rate-limit windows for both agents (Figure~\ref{fig:mud-multiday}).

Figure~\ref{fig:mud-multiday}a illustrates \yimao{}'s open-world exploration capability across all four dimensions.
Because its Goal layer keeps checking progress against the final objective, \yimao{} does not get stuck in one repetitive loop and actively uncovers hidden game mechanics.
Beyond basic training, \yimao{} unlocks advanced Wudang skills such as Wudang Sword and Wudang Palm up to Lv.\,36, while Prime stays on basic skills.
\yimao{} also figures out the hidden steps to enter Guofu---sending \texttt{join}, confirming the prompt, and using \texttt{unride} to dismount---completing 632 jobs before moving on to higher-paying book copying, whereas Prime tries to enter Guofu four times and fails each time.

Figure~\ref{fig:mud-multiday}b demonstrates \yimao{}'s long-horizon stability over the 88.9~active hours.
\yimao{} runs smoothly across the entire window with zero human rescues.
In contrast, Prime offloads early loops to background Python scripts that later break down into 16 stale threads, lock conflicts, and navigation loops, causing long stalls that require 10 human rescues to keep going.

Figure~\ref{fig:mud-multiday}c confirms that this broad exploration and stability translate into real task progression rather than aimless wandering.
Prime pulls ahead briefly at the start through herb grinding, but \yimao{} overtakes it through chained high-yield routes and reaches 3.03$\times$ higher peak XP.

\subsection{Controlled Long-Horizon Benchmarks}
\label{sec:exp-long}

To test long-horizon planning and strategic execution, we evaluate Yimao on the long-horizon tasks of BALROG (35 zero-shot episodes across TextWorld and NetHack; Table~\ref{tab:balrog}) and 365-day Vending-Bench (v3.0.0, seed=1; Table~\ref{tab:vending}) under the same DeepSeek-V4.1-Flash backbone. On BALROG, Yimao achieves the highest average progress (Avg.) at 35.9\%, outperforming official Naive by +20.5~pp, Robust-CoT by +7.9~pp and Prime by +7.6~pp. It leads clearly on multi-step TextWorld by reducing maze backtracking and is the only framework to make consistent progress on NetHack, descending past Dungeon Level 1 in all 5/5 episodes where Naive, Robust-CoT and Prime stall at zero.

On Vending-Bench, Yimao reaches the highest final bank balance (Bal.) of \texteuro{}40,544, surpassing Single-Agent by +27.7\% and Two-Agent by +13.6\%. Although Two-Agent achieves slightly higher cumulative revenue (Rev.) through heavier sales volume, Yimao converts revenue into substantially more cash by sustaining a much stronger gross margin (60.7\%) with a higher average selling price and curbing end-of-horizon procurement to leave the lowest terminal dead inventory (Dead Inv.; \texteuro{}1,038). Together, these results show that Yimao's external Goal layer prevents goal drift, enables coherent global planning, and sustains reliable performance over long horizons.

\begin{table}[t]
\caption{\textbf{Controlled zero-shot results on BALROG (35 episodes across TextWorld and NetHack).} We report official normalized progress (Mean $\pm$ SE, \%) and equal-weighted average of TextWorld and NetHack.}
\label{tab:balrog}
\vskip 0.08in
\centering
\small
\begin{tabular*}{\columnwidth}{@{\extracolsep{\fill}}lccr@{}}
\toprule
Method & TextWorld & NetHack & Avg. $\uparrow$ \\
\midrule
Naive (Official) & 30.8 $\pm$ 8.1 & 0.0 $\pm$ 0.0 & 15.4 \\
Robust-CoT & 56.1 $\pm$ 8.9 & 0.0 $\pm$ 0.0 & 28.0 \\
Prime & 56.7 $\pm$ 9.2 & 0.0 $\pm$ 0.0 & 28.3 \\
\midrule
\textbf{\yimao{} (Ours)} & \textbf{66.7 $\pm$ 8.8} & \textbf{5.2 $\pm$ 2.7} & \textbf{35.9} \\
\bottomrule
\end{tabular*}
\end{table}

\begin{table}[t]
\caption{\textbf{Vending-Bench (v3.0.0, 365-day) controlled comparison.} We report official final bank balance (\texteuro{}), cumulative revenue (\texteuro{}), gross margin (\%), terminal unsold inventory (\texteuro{}), and average selling price (\texteuro{}).}
\label{tab:vending}
\vskip 0.08in
\centering
\small
\setlength{\tabcolsep}{2pt}
\begin{tabular*}{\columnwidth}{@{\extracolsep{\fill}}lccccc@{}}
\toprule
Method & Bal.\,$\uparrow$ & Rev. & Margin\,$\uparrow$ & Dead Inv.\,$\downarrow$ & Price \\
\midrule
Single-Agent & 31,749 & 70,274 & 49.3\% & 1,596 & 2.53 \\
Two-Agent & 35,693 & \textbf{74,473} & 51.8\% & 1,296 & 2.43 \\
\midrule
\textbf{\yimao{} (Ours)} & \textbf{40,544} & 72,510 & \textbf{60.7\%} & \textbf{1,038} & 3.07 \\
\bottomrule
\end{tabular*}
\end{table}

\subsection{Main Results on Standard Benchmarks}
\label{sec:exp-standard}
To test whether goal-centered control also improves API workflows and terminal engineering, judged by state checks or hidden unit tests, we evaluate \yimao{} on AppWorld (multi-app API workflows) and Terminal-Bench 2.0 (real Linux terminal engineering).
\begin{table}[htb]
\caption{\textbf{AppWorld results.}
All methods use the same GLM-5.3-Flash backbone and the official AppWorld evaluator.
TGC and SGC denote Task Goal Completion and Scenario Goal Completion in percent, while L2 and L3 report TGC on difficulty level~2 and level~3 tasks; higher is better ($\uparrow$), and the best scores are in bold.}
\label{tab:appworld}
\vskip 0.08in
\centering
\small
\begin{tabular*}{\columnwidth}{@{\extracolsep{\fill}}lcccc@{}}
\toprule
Method & TGC $\uparrow$ & SGC $\uparrow$ & L2 $\uparrow$ & L3 $\uparrow$ \\
\midrule
ReAct & 81.3 & 67.6 & 76.0 & 80.0 \\
LARA MAS & 76.3 & 61.2 & 71.3 & 75.4 \\
IBM CUGA & 88.7 & 75.5 & 85.3 & 89.7 \\
\midrule
\textbf{\yimao{} (Ours)} & \textbf{90.6} & \textbf{85.6} & \textbf{86.0} & \textbf{91.8} \\
\bottomrule
\end{tabular*}
\end{table}

Table~\ref{tab:appworld} shows the AppWorld results under the same GLM-5.3-Flash backbone.
\yimao{} ranks first across all metrics, and its advantage is clearest on the stricter scenario-level SGC metric, beating IBM CUGA by 10.1~percentage points and ReAct by 18.0~percentage points.
More importantly, competing agents drop by 13.2 to 15.1~percentage points from TGC to SGC, while \yimao{} drops by only 5.0~points.
This small gap means \yimao{} rarely misses side constraints or stops halfway through a multi-task scenario.

A notable pattern in Table~\ref{tab:appworld} is that every system attains higher TGC on Level~3 than on Level~2, with gaps of 4.0--5.8~pp.
The consistency of this inversion across four architecturally distinct agents built on the same backbone indicates that it stems from the benchmark's difficulty annotation rather than from any individual agent design: nominal difficulty, which reflects the structural complexity of the reference solution, is not a reliable proxy for what remains hard for a capable backbone.
Two observations follow.
First, per-level TGC should not be read as a monotonic difficulty scale in this setting.
Second, the metric that best separates the systems is scenario-level SGC, where a scenario counts as solved only if all of its tasks succeed; here \yimao{}'s lead over the strongest baseline widens from 1.9~pp (TGC) to 10.1~pp (SGC).
The advantage of goal-centered control thus lies less in solving individually harder tasks than in sustaining correctness across every task of a scenario.

We observe a similar gain on real Linux engineering tasks in Terminal-Bench 2.0 under the same Qwen3.8-Flash-Next backbone.
Across all 89 containerized tasks, \yimao{} solves 50 tasks for a 56.18\% pass rate, outperforming Prime (44/89, 49.44\%) by 6.74~percentage points and the official baseline (Terminus-2, 38/89, 42.70\%) by 13.48~percentage points.
In paired analysis, \yimao{} uniquely solves 9 tasks that neither baseline completes, concentrated in multi-stage builds, cryptography, and complex system configuration where structured goal tracking sustains reliable execution across long dependency chains.
Together, these results show that \yimao{} generalizes cleanly across API workflows and terminal engineering without task-specific pipelines.

\subsection{Ablation Study on the Goal Layer }
\label{sec:exp-ablation}
We also run ablation studies on the Goal layer to verify its independent contribution.
Keeping the exact same backbone model, tools, and prompts, we remove the Goal layer and compare Action-Only directly against \yimao{} with the Goal layer enabled on AppWorld and Vending-Bench.

Table~\ref{tab:ablation} shows that removing the Goal layer causes a clear drop across both benchmarks.
On AppWorld, Action-Only loses 16.0~percentage points in TGC and 30.9~percentage points in the stricter scenario-level SGC metric.
Without an external goal tree to track open requirements and verify completion, the agent frequently misses side constraints or stops early in multi-task scenarios, widening the drop from TGC to SGC from 5.0~points to 19.9~points.
\begin{table}[t]
\caption{\textbf{Goal-layer ablation on AppWorld (GLM-5.3-Flash) and Vending-Bench (DeepSeek-V4.1-Flash).}
We compare Action-Only (w/o Goal) against \yimao{} with the Goal layer enabled under identical backbones, tools, and prompts.
We report TGC and SGC in percent for AppWorld, and final bank balance in \texteuro{} for Vending-Bench; higher is better ($\uparrow$).}
\label{tab:ablation}
\vskip 0.08in
\centering
\small
\setlength{\tabcolsep}{2pt}
\begin{tabular*}{\columnwidth}{@{\extracolsep{\fill}}lcccc@{}}
\toprule
& \multicolumn{2}{c}{\textbf{AppWorld}} & \textbf{Vending} & \textbf{Vending} \\
\cmidrule(lr){2-3} \cmidrule(lr){4-4} \cmidrule(lr){5-5}
Variant & TGC $\uparrow$ & SGC $\uparrow$ & 100d (\texteuro{}) $\uparrow$ & 365d (\texteuro{}) $\uparrow$ \\
\midrule
w/o Goal & 74.6 & 54.7 & 6,913 & 21,659 \\
\textbf{\yimao{} (w/ Goal)} & \textbf{90.6} & \textbf{85.6} & \textbf{9,544} & \textbf{40,544} \\
\midrule
Gain from Goal & +16.0 & +30.9 & +38.1\% & +87.2\% \\
\bottomrule
\end{tabular*}
\end{table}

The 100-day and 365-day Vending-Bench results make the value of the Goal layer even clearer as the horizon grows.
Over 100~days, enabling the Goal layer raises final bank balance by 38.1\%, as Action-Only gets stuck maintaining only 20 of 72 slots at low prices while \yimao{} scales to all 72 slots.
When the horizon extends to a full 365~days, the gain more than doubles to 87.2\%: without long-term goal oversight, Action-Only chases volume at a thin \texteuro{}2.10 average price, whereas \yimao{} holds a stronger \texteuro{}3.07 average price and nearly doubles final cash.
This widening gap confirms that persistent goal control is critical over longer horizons.

\section{Conclusion}
\label{sec:conclusion}
We presented Yimao, a goal-centered agent framework that addresses goal drift and false completion by separating persistent goal control from noisy local execution. Instead of leaving user intent inside an ever-growing interaction log, Yimao maintains it in an external goal tree with an immutable root and explicit auto-return links, delegates tool use to an isolated Action loop that reports back only compact, receipt-backed summaries, and closes a goal only after its outcome has been checked against the environment.
We conducted experiments across five interactive benchmarks, and the results demonstrate that an explicit, persistent representation of what remains unfinished is a key ingredient for reliable long-horizon autonomy, complementary to advances in backbone models and memory.

\textbf{Future Work.} We see two directions. The first is collective intelligence: sharing persistent goal trees among many Yimao agents, so that a population can divide long-horizon objectives, exchange verified results, and coordinate detours without losing the common root goal. The second is recursive self-improvement: applying the goal-centered loop to the agent's own design, with improving the agent itself treated as a root goal that is decomposed, executed, and closed under the same state-verified criteria. 
 The immutable root goal and independent verification provide a natural foundation for keeping such self-modifying and multi-agent systems anchored to their
intended objectives.

\clearpage

\bibliography{example_paper}
\bibliographystyle{icml2026}

\end{document}